\documentclass[a4paper,fleqn]{cas-dc}

\usepackage[numbers]{natbib}

\usepackage{tikz}
\usepackage{pgfplots}
\pgfplotsset{compat=1.18}
\usepackage{subcaption}
\usetikzlibrary{fit, backgrounds}
\usetikzlibrary{positioning,calc,arrows.meta,shapes.geometric}

\usepackage[table]{xcolor}
\definecolor{lightgrayrow}{RGB}{245,245,245}
\usepackage{amsmath}
\usepackage{fontawesome5}
\usepackage{xurl}

\usepackage{tabularx}
\usepackage{chngcntr}

\usepackage[switch]{lineno} 

\def\tsc#1{\csdef{#1}{\textsc{\lowercase{#1}}\xspace}}
\tsc{WGM}
\tsc{QE}
\tsc{EP}
\tsc{PMS}
\tsc{BEC}
\tsc{DE}

\begin{document}
\renewcommand{\lastpage}{\MainPageTotal} 
\let\WriteBookmarks\relax

\shorttitle{} 
\shortauthors{Bashir, A. et~al.}

\title [mode = title]{FruitPoseFormer: Multi-Instance Fruit Pose Estimation with Support-Conditioned Spatial Readout}

\author[1,5]{Al Bashir}[orcid=0000-0003-2168-2840]
\ead{albashir@tamu.edu}
\credit{Conceptualization, Methodology, Formal analysis, Data curation, Validation, Visualization, Writing original draft – review \& editing}

\author[2]{Razia Sultana Rimi}[orcid=0009-0000-1718-8415]
\ead{rimi7.cse@gmail.com}
\credit{Data curation, Writing – review \& editing}

\author[1,3]{Partho Ghose}[orcid=0000-0002-5840-2008]
\ead{partho.ghose@tamu.edu}
\credit{Writing – review \& editing}

\author[1]{Robert G. Hardin}
\ead{robert.hardin@ag.tamu.edu}
\credit{Writing – review \& editing}

\author[4]{Joshua Peeples}[orcid=0000-0001-7861-7789]
\ead{jpeeples@tamu.edu}
\credit{Writing – review \& editing}

\author[1,5]{Azlan Zahid}[orcid=0000-0001-6202-8680]
\cormark[1]
\ead{azlan.zahid@tamu.edu}
\credit{Conceptualization, Supervision, Funding acquisition, Writing – review \& editing}

\affiliation[1]{organization={Department of Biological \& Agricultural Engineering, Texas A\&M University},
                city={College Station},
                state={TX},
                postcode={77843}, 
                country={USA}}
                
\affiliation[2]{organization={Department of Computer Science \& Engineering, Stamford University Bangladesh},
                city={51 Siddheswari, Dhaka},
                postcode={1217}, 
                country={Bangladesh}}    

\affiliation[3]{organization={Department of Computer Science, University of Idaho},
                city={Moscow},
                state={ID},
                postcode={83844}, 
                country={USA}}
                
\affiliation[4]{organization={Department of Electrical \& Computer Engineering, Texas A\&M University},
                city={College Station},
                state={TX},
                postcode={77843}, 
                country={USA}}           
     
\affiliation[5]{organization={Texas A\&M AgriLife Research, Texas A\&M University System},
                city={Dallas},
                state={TX},
                postcode={75252}, 
                country={USA}}
                
                
\cortext[cor1]{ Corresponding author}
\nonumnote{%
  \href{https://github.com/TAMU-ARIA-Lab/FruitPoseFormer}{%
    \faGithub\ Code and Data%
  }%
  }

\begin{abstract}
Robotic fruit harvesting requires accurate fruit pose estimation to support target selection and detachment. Existing detector-based approaches rely on predefined fruit regions, while general-purpose multi-instance pose estimators are not tailored to fruit geometry.  This paper presents FruitPoseFormer, a detector-free framework for jointly detecting fruit instances and estimating their keypoints directly from RGB images. Geometry-aware instance queries predict fruit regions that guide a support-conditioned spatial keypoint estimation module. Keypoint coordinates are decoded from spatial probability distributions, while a distribution-informed pose-quality module improves pose selection without modifying the predicted coordinates. Evaluated on strawberry, apple, and tomato datasets against five multi-instance pose estimation baselines, FruitPoseFormer achieves F1 scores of 94.42\%, 82.35\%, and 88.22\%, respectively, outperforming the strongest baselines by 0.56, 14.66, and 19.61 percentage points. Distribution-informed scoring further improves F1 by up to 8.42 percentage points over native objectness. These results demonstrate the effectiveness of integrating instance detection, spatial keypoint estimation, and pose-quality assessment for multi-instance fruit pose estimation.
\end{abstract}



\begin{keywords}
Fruit pose estimation \sep
Multi-instance pose estimation \sep
Vision transformer \sep
Landmark localization \sep
Pose quality assessment \sep
Robotic harvesting
\end{keywords}
\maketitle

\section{Introduction}
Accurate fruit pose estimation, recovering ordered semantic landmarks that encode attachment regions, calyx positions, and fruit orientation, is essential for guiding robotic harvesting operations. However, estimating poses of multiple fruits in complex agricultural environments remains challenging due to occlusion, overlapping instances, variations in fruit geometry, and complex backgrounds. Existing methods approach this in two ways: region-based estimators such as ALF-PoseNet ~\cite{Bashir2026ALFPoseNet} rely on a separate detector to localize each fruit before estimating its pose, making recovery impossible when a fruit is missed upstream; bottom-up methods such as Kim et al.~\cite{Kim2023TomatoPose} associate landmarks across the full scene but do not enforce ordered instance-level configurations. This work proposes a detector-free framework that jointly addresses instance discovery and ordered landmark recovery from full images, removing a bottleneck in harvest-oriented perception.

Multi-person pose estimation offers a natural foundation for this joint formulation, with architectures that couple instance discovery and landmark localization without a separate detector ~\cite{Geng2021DEKR, Wang2022CID, Lu2024RTMO, Yang2023EDPose,Liu2023GroupPose}. However, the challenge goes beyond adapting these methods to a fruit-specific landmark schema. A fruit may remain recognizable even when its attachment region is partly hidden, while neighboring fruits can present similar local features \cite{Kim2023TomatoPose,Kok2024AppleOrientation}, requiring the estimator to associate landmark evidence with the correct instance across varying spatial scales. Furthermore, high fruit objectness does not establish that the complete landmark configuration has been accurately localized, motivating a representation that uses instance-specific spatial evidence for both localization and pose-quality assessment.

We introduce \emph{FruitPoseFormer}, a detector-free framework that jointly discovers fruit instances and predicts their ordered semantic landmarks from full images. Geometry-aware instance queries are initialized from visual seeds and refined using global context and sparse multiscale features to predict fruit supports, spatial regions that define where landmark evidence is gathered, rather than RGB crops supplied by a separate detector. Within each predicted support, semantic landmark queries evaluate spatial evidence on a shared 25×25 lattice, iteratively refining their states and coordinate references through visual correlation and geometric conditioning. Continuous landmark coordinates are decoded from the resulting spatial distributions through expectation~\cite{Sun2018Integral}, and the same distributions inform a separate pose-quality readout that combines fruit objectness with distribution concentration, support-boundary mass, and peak–expectation agreement to improve complete-pose selection without modifying predicted coordinates or suppression order. Our main contributions are:
\begin{itemize}
    \item A detector-free full-image framework that couples geometry-aware instance queries with a support-conditioned spatial landmark readout, jointly discovering fruit instances and recovering their ordered semantic landmarks without external detection.

    \item Spatial landmark distributions for continuous coordinate estimation through expectation decoding, with Gaussian supervision that improves both early optimization and final pose recovery.

    \item Evaluated the framework on Strawberry, Apple, and Tomato against five reproduced multi-instance pose estimators under a common pose-matching protocol, and analyzed input resolution, spatial supervision, pose selection, and raw-pose availability.
\end{itemize}

\section{Related Work}
\label{sec:related_works}

\paragraph{Harvesting-oriented fruit geometry.}
Fruit-pose methods represent harvesting-relevant geometry, from attachment landmarks to the arrangement of fruit-bearing organs. Kim et al.~\cite{Kim2023TomatoPose} recover multiple tomato--pedicel configurations through bottom-up part association, estimating fruit-center, calyx, abscission-zone, and branch-point keypoints across the full scene. TPM and TPMv2 combine keypoint prediction with geometric reconstruction for tomato bunches, extending to 3D geometry in the latter\cite{Zhang2022TomatoPose,Zhang2023TPMv2}. Other studies estimate melon fruit--pedicel poses from weakly localized fruit regions~\cite{Kang2025MelonPose}, strawberry calyx and harvesting points~\cite{Dai2025StrawberryKeypoint}, and estimate apple orientation using keypoints and contour geometry \cite{Kok2024AppleOrientation}. Our earlier ALF-PoseNet~\cite{Bashir2026ALFPoseNet} estimates semantic landmarks from single-fruit regions and uses detector-provided boxes for multi-instance inference. These methods differ in their geometric targets, crop types, and treatment of fruit instances, but share a common limitation: none jointly discovers fruit instances and recovers their complete ordered landmark geometry from a full image without external detection. FruitPoseFormer addresses this directly, coupling full-image instance discovery with support-conditioned landmark localization and pose-quality selection.

\paragraph{Query-based set prediction for pose.}
DETR formulates object detection as set prediction with Transformer queries and bipartite matching~\cite{Carion2020DETR}, while Deformable DETR uses sparse multiscale sampling around reference locations \cite{Zhu2021DeformableDETR}. For multi-person pose, PETR uses hierarchical pose and joint decoding \cite{Shi2022PETR}, whereas ED-Pose treats person- and keypoint-level localization as box-detection tasks~\cite{Yang2023EDPose}. GroupPose combines instance and semantic keypoint queries through within-instance and same-type across-instance attention, without person-box supervision~\cite{Liu2023GroupPose}. FruitPoseFormer likewise adopts set prediction, but initializes fruit queries from image-derived geometric seeds and uses each predicted support to define where semantic landmarks read spatial evidence. The support guides feature sampling rather than supplying an external RGB crop.

\paragraph{Spatial representations for landmark localization.}
Spatial detail and coordinate decoding both affect landmark accuracy. HRNet reserves high-resolution features through multiscale fusion \cite{Sun2019HRNet}, while DARK and UDP address errors from coordinate encoding, decoding, and spatial transformations \cite{Zhang2020DARK,Huang2020UDP}. Integral regression obtains continuous coordinates by taking the expectation of a spatial response~\cite{Sun2018Integral}; SimCC instead classifies the horizontal and vertical coordinates separately \cite{Li2022SimCC}. FruitPoseFormer follows expectation decoding but forms landmark spatial distributions on a shared two-dimensional lattice defined by each predicted fruit support. Semantic state, instance context, and sampled visual features iteratively refine the landmark states and coordinate references. The distributions provide both continuous coordinates and spatial statistics for pose selection.

\paragraph{Localization quality and prediction selection.}
Recognition confidence need not reflect localization accuracy. IoU-Net estimates box overlap for localization-aware selection \cite{Jiang2018IoUNet}, while GFLV2 predicts localization quality from statistics of learned box-coordinate distributions \cite{Li2021GFLV2}. Pose estimation has related precedents: DEKR uses a learned rescoring network to predict object keypoint similarity~\cite{Geng2021DEKR}, and ProbPose models keypoint location, presence within or outside the activation window, and visibility~\cite{Purkrabek2025ProbPose}.FruitPoseFormer applies distribution-informed selection to the \emph{complete fruit pose}. After native-score duplicate suppression, a lightweight readout combines objectness with landmark-distribution concentration, support-boundary mass, and peak--expectation agreement. Fitted with the neural estimator frozen, it selects among surviving poses without changing their coordinates or suppression order. Its score is not interpreted as a calibrated probability of correctness.

\section{Method}
\label{sec:method}

\begin{figure*}
\centering
\includegraphics[width=\textwidth]{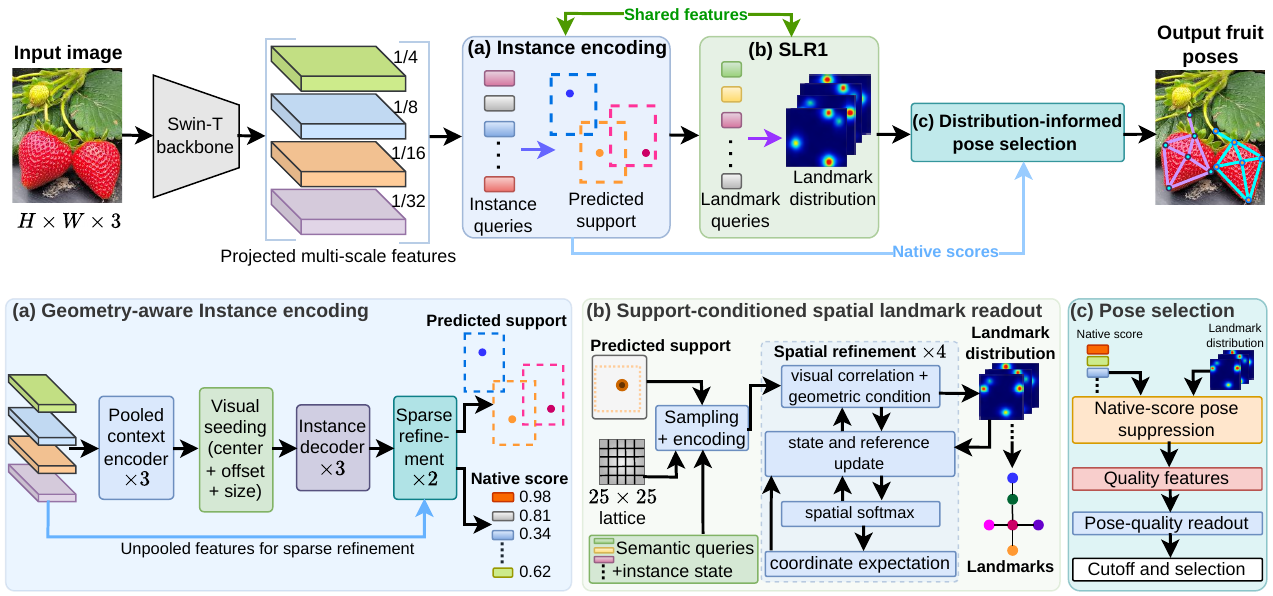}
\caption{
Overview of FruitPoseFormer. A Swin-T backbone extracts multiscale features. (a) Geometry-aware visual seeds combine pooled global context with sparse sampling of unpooled features to predict instance states, supports, and native scores. (b) Semantic landmark queries iteratively refine their states and coordinates on a shared spatial lattice within each predicted support. (c) Native-score pose suppression precedes distribution-informed quality selection, without changing the retained landmark coordinates.}
\label{fig:fruitposeformer_architecture}
\end{figure*}

Given a full RGB image $I\in\mathbb{R}^{H\times W\times 3}$, FruitPoseFormer predicts a variable-size set of fruit poses. Each instance has an ordered set of $K$ semantic landmarks, $\widehat{\mathbf P}_i=\{\widehat{\mathbf p}_{ik}\}_{k=1}^{K}$, a predicted support $\widehat{\mathbf b}_i$, and a native objectness score $s_i$. The network maintains a fixed capacity of $Q$ hypotheses; duplicate suppression and pose-quality selection determine the final output set.

Figure~\ref{fig:fruitposeformer_architecture} outlines the three stages of FruitPoseFormer. Geometry-aware instance encoding produces fruit-instance states, supports, and native scores from multiscale image features. The support-conditioned spatial landmark readout (SLR1) estimates landmark distributions within each predicted support and decodes continuous coordinates. Native-score pose suppression then removes duplicates, and a distribution-informed pose-quality readout (PQR1) selects the final poses. The instance and landmark modules are trained jointly; PQR1 is fitted afterward with the neural estimator frozen.

\subsection{Geometry-aware instance encoding}
\label{sec:instance_encoding}

\paragraph{Multiscale image representation.}
A Swin-T backbone~\cite{Liu2021Swin} extracts four image-aligned feature levels. After a $1\times1$ projection and GroupNorm, the features are denoted by
\[ \mathbf F_\ell \in \mathbb{R}^{H_\ell\times W_\ell\times D},
\quad
H_\ell=\frac{H}{s_\ell},
\quad
W_\ell=\frac{W}{s_\ell}
\]
with $\ell\in\{0,1,2,3\}$ and strides $s_\ell\in\{4,8,16,32\}$. For global instance reasoning, each level is adaptively average-pooled to a fixed grid, flattened into tokens, and augmented with two-dimensional sinusoidal positional encodings and a learned level embedding. A Transformer encoder processes the concatenated tokens to produce global memory $\mathbf M$. The unpooled maps $\{\mathbf F_\ell\}$ remain available for spatial instance and landmark refinement, preserving local detail alongside compact global context.

\paragraph{Visual query initialization.}
Convolutional heads on the highest-resolution map $\mathbf F_0$ predict center likelihood, two-dimensional sub-cell offsets, and support sizes. We select $3\times3$ local maxima from the center map and retain the top-$Q$ candidates. For candidate $i$ at feature cell $(j_x,j_y)$, let $\mathbf o_i=(o_{ix},o_{iy})$ be its raw offset. The initial normalized center is:
\begin{equation}
\begin{split}
&\boldsymbol\delta_i = \frac{1}{2}\tanh(\mathbf o_i),\\
&\mathbf c_i^{0} = \operatorname{clip}_{[0,1]} \left(
\frac{j_x+\frac12+\delta_{ix}}{W_0}, \frac{j_y+\frac12+\delta_{iy}}{H_0} \right)
\end{split}
\label{eq:seed_center}
\end{equation}
where $(H_0,W_0)$ are the dimensions of $\mathbf F_0$. The bounded displacement $\boldsymbol\delta_i\in[-0.5,0.5]^2$ refines the location within its feature cell. A sigmoid size prediction $\mathbf w_i^0\in[0,1]^2$ defines the seed support $\mathbf b_i^0=(\mathbf c_i^0,\mathbf w_i^0)$. The visual feature at the selected cell, a learned instance embedding, and an embedding of $\mathbf b_i^0$ initialize query $\mathbf q_i^0$. A Transformer decoder $\mathcal D$ attends to $\mathbf M$ to produce the initial instance state $\mathbf u_i^{(0)}\in\mathbb R^D$.

\paragraph{Sparse multiscale refinement.}
The global decoder establishes an image-conditioned instance
hypothesis, but precise support estimation additionally requires local
evidence. To refine each support using local evidence, we sample from the first three unpooled feature levels at two successive stages. Learned bounded offsets adjust a center-plus-eight-point pattern, yielding nine samples per level and $27$ per stage. Attention weights are normalized across these samples, and their weighted features are fused residually with the instance state. The second stage uses a smaller sampling radius. An internal search support is initialized from a stop-gradient copy of the current support estimate. Its center is updated after the first stage, while its size remains fixed for the second-stage search. This sampling geometry is distinct from the final supervised support. From the twice-refined state $\mathbf u_i$, the final support and native objectness are predicted as:
\begin{equation}
\widehat{\mathbf b}_i = \sigma\!\left[ \operatorname{logit}(\mathbf b_i^0) +h_b(\mathbf u_i) \right],
\quad
s_i=\sigma(h_o(\mathbf u_i))
\label{eq:instance_outputs}
\end{equation}
where $h_b$ predicts four residual support parameters relative to $\mathbf b_i^0$, and $h_o$ predicts the objectness logit. SLR1 uses $\widehat{\mathbf b}_i$ for spatial sampling; $s_i$ is retained for subsequent pose suppression and selection.

\subsection{Support-conditioned spatial landmark readout}
\label{sec:slr}

SLR1 predicts $K$ semantic landmarks for each instance. Instead of
regressing coordinates directly from the instance state, it evaluates
landmark-specific evidence inside the predicted support and iteratively
refines each landmark state and coordinate.

\paragraph{Support lattice and visual keys.}
Let the predicted support be $\widehat{\mathbf b}_i=(\mathbf c_i,\mathbf w_i)$, with normalized center $\mathbf c_i\in[0,1]^2$ and width--height
$\mathbf w_i\in[0,1]^2$. SLR1 expands it by $\rho$, subject to a minimum normalized span $\mathbf m$:
\begin{equation}
\begin{aligned}
\overline{\mathbf w}_i
&=
\max(\rho\mathbf w_i,\mathbf m),\\
\boldsymbol\ell_i
&=
\operatorname{clip}_{[0,1]}
\left(
\mathbf c_i-\frac{\overline{\mathbf w}_i}{2}
\right),\\
\mathbf h_i
&=
\operatorname{clip}_{[0,1]}
\left(
\mathbf c_i+\frac{\overline{\mathbf w}_i}{2}
\right)
\end{aligned}
\label{eq:support}
\end{equation}
Here, maximum and clipping operations are elementwise; $\boldsymbol\ell_i$ and $\mathbf h_i$ are the sampling-support
corners.

A regular $G\times G$ lattice is placed within these bounds:
\begin{equation}
\mathbf x_{ir} = \boldsymbol\ell_i + (\mathbf h_i - \boldsymbol\ell_i)\odot\boldsymbol\eta_r,
\quad
r=1,\ldots,S,\quad S=G^2
\label{eq:lattice}
\end{equation}
Here, $\boldsymbol\eta_r\in[0,1]^2$ is the fixed relative lattice coordinate, $\mathbf x_{ir}$ its normalized image coordinate, and $\odot$ denotes elementwise multiplication. The support defines feature-sampling sites, not an RGB crop; no ground-truth support is used at inference.

The first three unpooled levels are projected to $d$ dimensions, bilinearly sampled at $\{\mathbf x_{ir}\}_{r=1}^{S}$, fused, and locally encoded as spatial visual keys:
\begin{equation}
\mathbf E_i = \{\mathbf E_{ir}\}_{r=1}^{S},
\quad
\mathbf E_{ir}\in\mathbb R^d.
\end{equation}
The lattice and visual keys are computed once per instance and shared
across landmarks and refinement stages.

\paragraph{Semantic spatial refinement.}
For landmark $k$ of instance $i$, the initial state and coordinate
reference are:
\[
\mathbf a_{ik}^{0} = P_u(\mathbf u_i)+\mathbf e_k,
\quad
\widehat{\mathbf p}_{ik}^{0} = \frac{\boldsymbol\ell_i+\mathbf h_i}{2}
\]
where $P_u$ projects into the landmark-state space, $\mathbf e_k$ is a learned semantic embedding, and the support center initializes the coordinate. At stage $t$, the previous coordinate and predicted support size condition the state:
\begin{equation}
\widetilde{\mathbf a}_{ik}^{t} = \mathrm{LN}_{t} \left(\mathbf a_{ik}^{t-1} + R[ \widehat{\mathbf p}_{ik}^{t-1}; \mathbf w_i ] \right)
\label{eq:condition}
\end{equation}
Here, $R:\mathbb R^4\rightarrow\mathbb R^D$ is a shared geometry embedding, $[;]$ denotes concatenation, and $\mathrm{LN}_{t}$ is stage-specific LayerNorm. For lattice site $r$, define $(u_r,v_r)=2\boldsymbol\eta_r-1$ and the relative spatial basis $\boldsymbol\psi_r=[u_r,v_r,u_r^2,v_r^2,u_rv_r]^\top$. The conditioned landmark state scores each site using visual and geometric evidence:
\begin{equation}
z_{ikr}^{t} = \frac{ \left\langle W_q^t\widetilde{\mathbf a}_{ik}^{t}, \mathbf E_{ir} \right\rangle }{\sqrt d} + \left( W_g^t\widetilde{\mathbf a}_{ik}^{t} \right)^\top \boldsymbol\psi_r  \label{eq:spatial_logits}
\end{equation}
The logit $z_{ikr}^{t}$ combines visual compatibility, through $W_q^t\widetilde{\mathbf a}_{ik}^{t}$ and key $\mathbf E_{ir}$, with a  query-conditioned spatial term. Here, $W_q^t$ projects into the $d$-dimensional visual-key space and $W_g^t$ predicts five coefficients for $\boldsymbol\psi_r$. The latter term supplies a learned relative-geometry prior, not a fixed fruit template.

\paragraph{Distribution-to-coordinate refinement.}
A spatial softmax gives each landmark a distribution over the lattice; its coordinate is the expectation:
\begin{equation}
\pi_{ikr}^{t} = \operatorname{softmax}_{r}(z_{ikr}^{t}),
\qquad
\widehat{\mathbf p}_{ik}^{t} = \sum_{r=1}^{S} \pi_{ikr}^{t}\mathbf x_{ir}.
\label{eq:expectation}
\end{equation}
With $\mathbf x_{ir}$ from Eq.~\eqref{eq:lattice}, expectation
decoding gives continuous coordinates within the support rather than
selecting only the peak lattice site, as in integral
regression~\cite{Sun2018Integral}. The same weights aggregate the
landmark's visual evidence:
\begin{equation}
\begin{split}
&\mathbf v_{ik}^{t} =
\sum_{r=1}^{S}
\pi_{ikr}^{t}\mathbf E_{ir},\\
&\mathbf a_{ik}^{t}
=
\mathbf a_{ik}^{t-1}
+
\Phi_t
\left(
[
\widetilde{\mathbf a}_{ik}^{t};
W_v\mathbf v_{ik}^{t}
]
\right)
\end{split}
\label{eq:state_update}
\end{equation}
Here, $W_v:\mathbb R^d\rightarrow\mathbb R^D$ projects the pooled
feature, and $\Phi_t$ is a stage-specific residual MLP. The updated
coordinate becomes the next spatial reference, while the state carries
refined semantic and visual evidence.

After $T$ stages, the coordinate expectations form
$\widehat{\mathbf P}_i$. A three-class visibility head is trained on
the final landmark states, but does not remove coordinates from the
returned pose. The final distributions are also retained for PQR1.

\subsection{Distribution-informed pose selection}
\label{sec:quality_selection}

Native objectness indicates whether a query represents a fruit, but
not whether its complete pose is accurate. We therefore separate
native-score duplicate suppression from pose-quality selection.

\paragraph{Native-score pose suppression.}
Predicted poses are first mapped to a common canonical frame. Let
$\mathbf p_{ik}$ be landmark $k$ of candidate $i$ in this frame and
$\widehat d_i$ the diagonal of its unexpanded landmark envelope. The
normalized distance between two candidate poses is
\begin{equation}
D(i,j)
=
\frac{
K^{-1}\sum_{k=1}^{K}
\|\mathbf p_{ik}-\mathbf p_{jk}\|_2
}{
\max\!\left[
\min(\widehat d_i,\widehat d_j),
\epsilon
\right]
}
\label{eq:pose_suppression}
\end{equation}
where $\epsilon$ prevents division by zero. In stable descending order
of native score $s_i$, a candidate is suppressed if
$D(i,j)\leq0.10$ for any previously retained candidate $j$. This step
uses predicted geometry alone. PQR1 acts afterward and cannot change
the suppression order or surviving coordinates.

\paragraph{Pose-quality descriptor.}
From the final landmark distribution
$\pi_{ikr}=\pi_{ikr}^{T}$, we compute four statistics: normalized
entropy $h_{ik}$, peak probability $a_{ik}$, support-boundary mass
$b_{ik}$, and normalized displacement $r_{ik}$ between the expectation
and peak site:
\begin{equation}
\begin{aligned}
h_{ik}
&=
-\frac{\sum_r\pi_{ikr}\log\pi_{ikr}}{\log S}, \quad
a_{ik} = \max_r\pi_{ikr},\\
b_{ik} &= \sum_{r\in\partial\mathcal G}\pi_{ikr}, \quad
r_{ik} = \frac{ \|\mathbf p_{ik}-\mathbf p_{ik}^{\rm peak}\|_2}{\max(\widehat d_i,1)}
\end{aligned}
\label{eq:quality_statistics}
\end{equation}
Here, $\partial\mathcal G$ is the lattice boundary and
$\mathbf p_{ik}^{\rm peak}$ the peak-site coordinate in the canonical
frame. Their landmark-wise means and extrema, together with native
objectness, form a nine-dimensional pose descriptor:
\begin{equation}
\begin{split}
\mathbf f_i=
\big[
&\operatorname{logit}(s_i),
\overline h_i,\max_k h_{ik},
\overline{\log a}_i,\min_k\log a_{ik},\\
&\log(1+100\overline b_i),
\log(1+100\max_k b_{ik}),\\
&\log(1+\overline r_i),
\log(1+\max_k r_{ik})
\big]^\top
\end{split}
\label{eq:quality_features}
\end{equation}
where an overbar denotes a landmark-wise mean; values are clipped
numerically before logarithms. After feature standardization, the
logistic readout gives a pose-quality score
\begin{equation}
q_i
=
\sigma
\left(
\beta_0+
\boldsymbol\beta^\top
\left[
(\mathbf f_i-\boldsymbol\mu)
\oslash
\boldsymbol\nu
\right]
\right)
\label{eq:quality_readout}
\end{equation}
where $\beta_0$ is the intercept,
$\boldsymbol\beta\in\mathbb R^9$ contains fitted coefficients, and
$\boldsymbol\mu,\boldsymbol\nu\in\mathbb R^9$ are feature means and
standard deviations estimated from native-suppression-retained TRAIN
predictions; $\oslash$ denotes elementwise division. The coefficient
on $\operatorname{logit}(s_i)$ is constrained to be positive.

\paragraph{Readout fitting and final output.}
With the neural estimator frozen, PQR1 is fitted on TRAIN predictions
retained after native-score suppression. A prediction is labeled
positive if at least one annotation lies within the normalized pose
gate. This is an eligible prediction--annotation edge, not a unique
one-to-one true-positive assignment; predictions on empty images are
negative. We minimize mean binary cross-entropy with an $L_2$ penalty
of $0.01/2$ on $\boldsymbol\beta$, leaving the intercept unpenalized
and constraining the native-logit coefficient to be positive. Because
the upstream predictions come from images used to train the neural
estimator, $q_i$ is not interpreted as an out-of-fold calibrated
probability of correctness.

For the suppression-retained index set $\mathcal S$ and selected
quality cutoff $\tau$, the final output is
$(\widehat{\mathbf P}_i^{\rm orig},q_i)$ for each $i\in\mathcal S$
with $q_i\geq\tau$; $\widehat{\mathbf P}_i^{\rm orig}$ denotes the
landmarks mapped to original image coordinates. PQR1 selects among
surviving poses without changing their coordinates.

\subsection{Training objective}
\label{sec:supervision}

\paragraph{Landmark-derived targets and set assignment.}
For annotation $j$, let $\mathbf y_{jk}$ be the normalized position
of landmark $k$ and $m_{jk}\in\{0,1\}$ its validity indicator. The
target scaffold is formed from the envelope of valid landmarks, given
a minimum normalized dimension, expanded by $20\%$ on each side, and
clipped to the image. This supervised scaffold differs from SLR1's
sampling-support expansion in Eq.~\eqref{eq:support}.

We use Hungarian assignment~\cite{Carion2020DETR} for set
prediction. The matching cost combines foreground confidence,
scaffold-center and size $L_1$ errors, generalized
IoU~\cite{Rezatofighi2019GIoU}, and mean landmark $L_1$ error. The
assignment $a(j)$ is shared across SLR1 stages; unmatched queries
are supervised as background.

\paragraph{Coordinate and spatial-distribution supervision.}
Let
\[
V=\sum_{j,k}m_{jk}
\]
be the number of valid landmarks across matched annotations in a
minibatch. At stage $t$, the normalized coordinate error is
\begin{equation}
E_t
=
\frac{
\sum_{j,k}
m_{jk}
\left\|
\widehat{\mathbf p}_{a(j)k}^{t}
-\mathbf y_{jk}
\right\|_1
}{
\max(V,1)
}
\label{eq:coordinate_error}
\end{equation}
The final landmark loss uses $E_T/2$ to average the two coordinate
components; intermediate stages use $E_t$. We also supervise each
matched landmark distribution with a Gaussian target $T_{jkr}$ on its
predicted-support lattice. The target is centered at the ground-truth
coordinate expressed relative to that support, uses standard deviation
$\sigma_g$ in lattice-cell units, and is normalized over $S$ sites.
Target construction treats the predicted-support bounds with
stop-gradient. The spatial-distribution loss is
\begin{equation}
\mathcal L_{\mathrm sp}
=
\frac{-1}{T\max(V,1)}
\sum_{t=1}^{T}
\sum_{j,k}
m_{jk}
\sum_{r=1}^{S}
T_{jkr}
\log\pi_{a(j)kr}^{t}
\label{eq:spatial_loss}
\end{equation}

If a ground-truth landmark lies outside the predicted support, its
auxiliary Gaussian target is projected to the support boundary; the
true coordinate in Eq.~\eqref{eq:coordinate_error} remains unchanged.

\paragraph{Auxiliary seed geometry.}
A focal-modulated binary cross-entropy supervises center occupancy at
quantized target locations. Offset and support-size regression use the
corresponding scaffold targets, but only for seed-map cells owned by a
single fruit: overlapping target centers do not define a unique offset
or size. This restriction applies only to auxiliary seed geometry. All
annotated fruits still contribute to Hungarian matching and objectness,
support, visibility, coordinate, and spatial-distribution losses.

\paragraph{Overall objective.}
Let $\mathcal L_{\rm obj}$ be sigmoid focal objectness loss;
$\mathcal L_{\rm ctr}$ and $\mathcal L_{\rm size}$ the matched support
center and size losses; $\mathcal L_{\rm GIoU}$ generalized-IoU loss;
and $\mathcal L_{\rm vis}$ three-class visibility cross-entropy.
Using $\mathcal L_{\rm kp}^{\rm final}=E_T/2$ and
$\mathcal L_{\rm kp}^{t}=E_t$ for intermediate stages, the neural
objective is
\begin{equation}
\begin{aligned}
\mathcal L_{\rm net}
={}&
2\mathcal L_{\rm obj}
+5\mathcal L_{\rm ctr}
+\mathcal L_{\rm size}
+\mathcal L_{\rm GIoU}
+5\mathcal L_{\rm kp}^{\rm final}\\
&+
\sum_{t=1}^{T-1}
\lambda_t
\mathcal L_{\rm kp}^{t}
+0.1\mathcal L_{\rm vis}
+\mathcal L_{\rm seed}
+0.25\mathcal L_{\rm sp}
\end{aligned}
\label{eq:total_loss}
\end{equation}
Here, $\mathcal L_{\rm seed}$ sums the visual-center, offset, and
support-size seed losses with unit weights; the intermediate landmark
weights are $(\lambda_1,\lambda_2,\lambda_3)=(0.5,1.25,2.5)$.

\subsection{Implementation and optimization}
\label{sec:optimization}

Unless stated otherwise, input resolution is $576\times960$. The
four Swin-T levels are projected to $D=256$ channels and pooled to
$24\times40$, $12\times20$, $6\times10$, and $3\times5$ grids for
global context ($1{,}275$ tokens). The Transformer encoder and
instance decoder each have three layers, eight attention heads, and
a feed-forward hidden dimension of $1024$. Sparse instance refinement
uses the first three unpooled levels in two stages, sampling nine
locations per level ($27$ per instance) with respective radii $3.0$
and $1.5$. Attention is normalized jointly over these samples.

SLR1 expands the predicted support by $\rho=1.5$, with minimum
normalized span
\[
\mathbf m=
\left[
\frac{16}{640},
\frac{16}{384}
\right],
\]
equivalent to $16$ canonical pixels or $24$ native-resolution pixels
before boundary clipping. Each support contains a $25\times25$
lattice ($G=25$, $S=625$). Features $\mathbf F_0,\mathbf F_1,
\mathbf F_2$ are projected from $D=256$ to $d=64$ channels and sampled
on the lattice. The three responses are summed with a factor $1/\sqrt3$,
then processed by depthwise $3\times3$ and pointwise $1\times1$
convolutions with GroupNorm and GELU, followed by channel-wise
LayerNorm to form the visual keys. SLR1 uses $T=4$ refinement stages;
the spatial target has $\sigma_g=1$ lattice cell.

Objectness uses sigmoid focal loss~\cite{Lin2017Focal} with
$\alpha=0.25$ and $\gamma=2$. Hungarian matching weights for
foreground, support center, support size, GIoU, and landmark
coordinates are $(2,5,1,1,5)$. PQR1 uses an $L_2$ slope penalty of $0.01/2$. Native-score
suppression uses $D(i,j)\leq0.10$, while PQR1 train labels use the
normalized pose-error gate of $0.10$.

Each fruit is trained separately for $180$ epochs with an
ImageNet-initialized Swin-T backbone. AdamW uses learning rates
$10^{-4}$ for non-backbone parameters and $10^{-5}$ for the backbone,
weight decay $0.05$, batch size four, and gradient-norm clipping at
$0.1$. A $5\%$ linear warmup precedes cosine decay. Augmentation
includes rotations within $\pm30^\circ$, scaling in $[0.75,1.25]$,
translation, horizontal flipping with the corresponding semantic
left--right permutation, photometric jitter, and blur. Training uses
mixed precision, with spatial probabilities and auxiliary seed targets
computed in FP32.

Neural checkpoints are selected by native-score validation F1 at the
predefined epochs $20,40,\ldots,180$, searching confidence cutoffs in
steps of $0.005$. After fixing the checkpoint, PQR1 is fitted on train
predictions and its cutoff is selected on validation. Neural weights,
the suppression rule, readout parameters, and cutoff are then frozen
for benchmark inference.

\section{Experiments}
\label{sec:experiments}
\subsection{Experimental protocol}
\label{sec:exp_protocol}

\paragraph{Datasets.}
We evaluate a self-collected Strawberry dataset and public Apple and
Tomato image datasets~\cite{apple2023data,tomato2023data}. Semantic
landmarks were annotated and stored in COCO keypoint format~\cite{lin2014microsoft}. Strawberry contains 1,223 images and 3,334 instances; Apple, 1,006 images and 2,254 instances; and Tomato, 804 images and 9,775 instances. Each dataset is divided into approximately 70\% training, 10\% validation, and 20\% testing images Table~\ref{tab:exp_data} summarizes the datasets. Strawberry and Tomato use six landmarks per fruit, and Apple uses five. A separate model is trained for each schema.

\begin{table}
\centering
\small
\setlength{\tabcolsep}{4pt}
\renewcommand{\arraystretch}{1.13}
\caption{Dataset splits, reported as images/instances. $K$ is the number
of semantic landmarks, and $Q$ is FruitPoseFormer's fixed query capacity.}
\label{tab:exp_data}
\begin{tabular}{lcccc}
\toprule
Dataset & Train & Validation & Test & $K/Q$ \\
\midrule
Strawberry & 856/2335 & 122/331 & 245/668 & 6/30 \\
Apple & 704/1577 & 101/227 & 201/450 & 5/30 \\
Tomato & 563/6846 & 81/984 & 160/1945 & 6/50 \\
\bottomrule
\end{tabular}
\end{table}

\paragraph{Model selection.}
Neural checkpoint selection uses native-score validation F1, following
Section~\ref{sec:optimization}. After freezing the selected checkpoint,
the pose-quality readout is fitted on training predictions and its cutoff
is selected on validation. The neural weights, suppression rule, readout,
and cutoff are then fixed for test evaluation. Augmentation, resolution,
and training-dynamics studies use validation; the benchmark and the
selected-component comparisons in Table~\ref{tab:component_ablation} use
the held-out test set.
\paragraph{Evaluation.}
For prediction $i$ and annotation $j$ in the same image, let
$\widehat{\mathbf p}_{ik}$ and $\mathbf y_{jk}$ denote landmark coordinates
in the common canonical evaluation frame. Let $\mathcal V_j$ contain
annotation $j$'s valid landmarks, and let $d_j$ be the diagonal of their
unexpanded envelope. The normalized pose error is
\begin{equation}
 e_{ij}=\frac{1}{|\mathcal V_j|\,d_j}
 \sum_{k\in\mathcal V_j}
 \left\|\widehat{\mathbf p}_{ik}-\mathbf y_{jk}\right\|_2.
 \label{eq:exp_nme}
\end{equation}
Pairs are eligible only when $e_{ij}\leq\gamma$, with $\gamma=0.10$.
Hungarian assignment on the gated costs gives one-to-one correspondences
within each image. We aggregate true positives (TP), false positives
(FP), and false negatives (FN) over the dataset.
For the matched set $\mathcal M$, matched normalized mean error is:
\[
 \mathrm{mNME}=\frac{1}{|\mathcal M|}
 \sum_{(i,j)\in\mathcal M}e_{ij}.
\]
Count mean absolute error over $N$ images is:
\[
 \mathrm{C\text{-}MAE}=\frac{1}{N}
 \sum_{n=1}^{N}|\widehat c_n-c_n|,
\]
where $\widehat c_n$ and $c_n$ are the returned and annotated fruit counts.
Thus, mNME measures localization conditional on successful matching;
F1 measures pose recovery, and C-MAE measures counting error. The
per-image F1 distribution is descriptive and is not averaged to obtain
the dataset-level F1.

\subsection{Results}
\label{sec:fp_results}
Table~\ref{tab:primary_results} summarizes FruitPoseFormer's performance at the frozen Quality operating point. Strawberry achieves the highest pose-recovery accuracy, with 94.42\% F1. The model also performs well on the substantially denser Tomato scenes, reaching 88.22\% F1 and 91.59\% precision across 1,945 annotated fruits. This demonstrates that full-image instance discrimination scales to dense scenes without sacrificing ordered landmark geometry. Apple is more challenging: its 82.35\% F1 reflects lower recall (77.78\%) than precision (87.50\%), indicating that missed poses remain a larger source of error than false-positive predictions. Across all three fruits, matched-pose NME remains at or below 0.05, indicating close landmark alignment for the instances that satisfy the pose-matching criterion.

\begin{figure}
  \centering
  \begin{subfigure}{0.95\linewidth}
  \includegraphics[width=\linewidth]{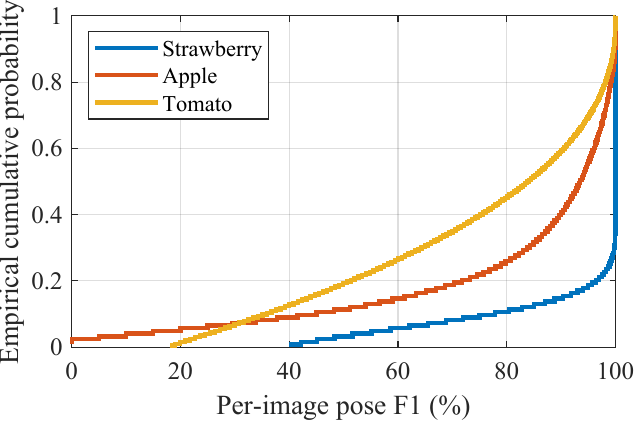}
  \caption{}
  \end{subfigure}
  \begin{subfigure}{0.95\linewidth}
    \includegraphics[width=\linewidth]{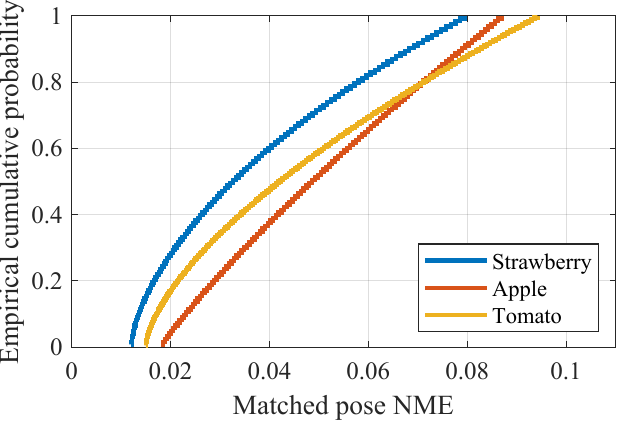}
    \caption{}
  \end{subfigure}
    \caption{Test-set empirical cumulative distributions of (a) per-image pose F1 and (b) normalized error for one-to-one matched fruit poses. The first measures variation in image-level recovery; the second measures localization conditional on matching.}
    \label{fig:primary_distributions}
\end{figure}

\begin{figure*}
\centering
\includegraphics[width=.85\textwidth]{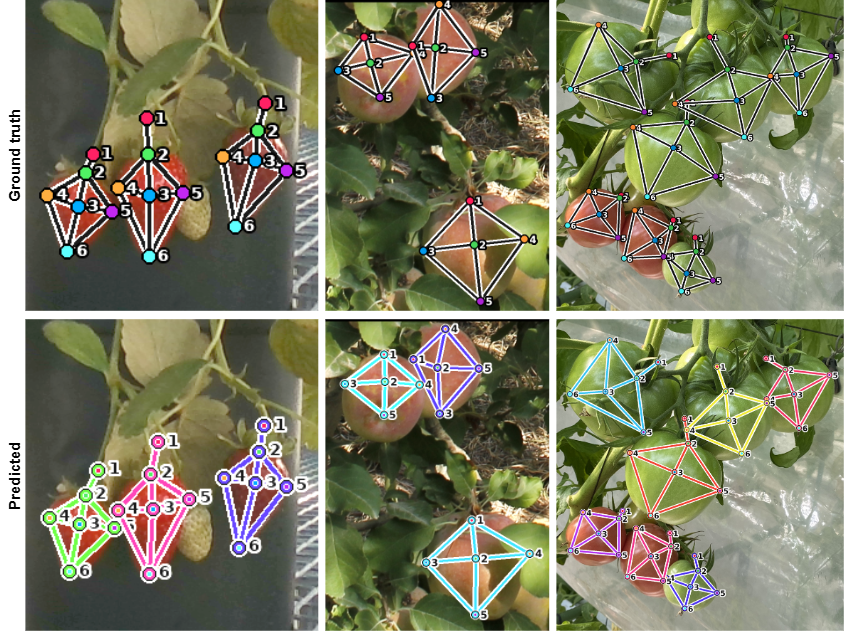}
\caption{Qualitative results for Strawberry, Apple, and Tomato (left to right). Ground-truth annotations are shown above the corresponding FruitPoseFormer predictions. Dark skeletons denote annotations; instance-specific colors denote predictions, and numbers identify semantic landmarks.}
\label{fig:qualitative_main}
\end{figure*}

\begin{table}
\centering
\small
\setlength{\tabcolsep}{1.8pt}
\renewcommand{\arraystretch}{1.12}
\caption{Primary FruitPoseFormer test results under the frozen quality operating point. mNME is computed on matched poses; C-MAE measures per-image fruit count error.}
\label{tab:primary_results}
\begin{tabular}{@{}lcccccc@{}}
\toprule
Dataset & P (\%) & R (\%) & F1 (\%)
& \shortstack{mNME$\downarrow$}
& \shortstack{C-MAE$\downarrow$} & TP/FP/FN \\
\midrule
Strawberry & 93.80 & 95.06 & 94.42 & 0.0370 & 0.130 & 635/42/33 \\
Apple & 87.50 & 77.78 & 82.35 & 0.05 & 0.279 & 350/50/100 \\
Tomato & 91.59 & 85.09 & 88.22 & 0.0461 & 1.125 & 1655/152/290 \\
\bottomrule
\end{tabular}
\end{table}
Figure~\ref{fig:primary_distributions} complements the pooled scores by separating image-level pose recovery from matched-pose localization. The per-image F1 distribution shows how complete-pose recovery varies across scenes, whereas the NME distribution describes landmark errors only for successfully matched fruits.
Figure~\ref{fig:qualitative_main} shows representative predictions across all three fruits, including instances affected by clutter, partial occlusion, and appearance variation, confirming that ordered landmark assignments remain consistent under the conditions typical of real harvest scenes. These predictions make attachment- and orientation-related geometry directly available to downstream grasping and manipulation stages.

\subsection{Comparison with multi-instance pose networks}
\label{sec:sota_comparison}
We compare FruitPoseFormer with five HPE models adapted for full-image fruit-pose estimation: CID-HRNet-W32~\cite{Wang2022CID}, DEKR-HRNet-W32~\cite{Geng2021DEKR}, RTMO-M~\cite{Lu2024RTMO}, ED-Pose-R50~\cite{Yang2023EDPose}, and GroupPose-R50~\cite{Liu2023GroupPose}. All models are evaluated on the same held-out test sets using a common pose-matching criterion. Table~\ref{tab:sota_comparison} reports the complete-system test performance across all three crops.

\begin{table*}
\centering
\small
\setlength{\tabcolsep}{4pt}
\renewcommand{\arraystretch}{1.12}
\caption{Full-image multi-instance pose estimation on the three fruit test sets. All methods use the same test populations and pose-matching criterion. mNME is conditional on matched poses, whereas C-MAE measures per-image count error. Model configurations and training budgets are method-specific.}
\label{tab:sota_comparison}
\begin{tabular}{lrrr@{\hspace{10pt}}rrr@{\hspace{10pt}}rrr}
\toprule
& \multicolumn{3}{c}{Strawberry} & \multicolumn{3}{c}{Apple} & \multicolumn{3}{c}{Tomato} \\
\cmidrule(lr){2-4}\cmidrule(lr){5-7}\cmidrule(lr){8-10}
Method & F1$\uparrow$ & mNME$\downarrow$ & C-MAE$\downarrow$
& F1$\uparrow$ & mNME$\downarrow$ & C-MAE$\downarrow$
& F1$\uparrow$ & mNME$\downarrow$ & C-MAE$\downarrow$ \\
\midrule
CID-HRNet-W32~\cite{Wang2022CID} & 89.36 & 0.0454 & 0.489 & 66.88 & 0.0533 & 0.592 & 66.61 & 0.0547 & 2.131 \\
DEKR-HRNet-W32~\cite{Geng2021DEKR} & 93.11 & 0.0388 & 0.179 & 67.69 & 0.0551 & 0.517 & 68.61 & 0.0546 & 1.675 \\
RTMO-M~\cite{Lu2024RTMO} & 88.81 & 0.0424 & 0.387 & 50.19 & 0.0567 & 1.174 & 59.57 & 0.0592 & 2.693 \\
ED-Pose-R50~\cite{Yang2023EDPose} & 84.75 & 0.0562 & 0.473 & 56.98 & \textbf{0.0448} & 1.159 & 61.67 & 0.0537 & 2.293 \\
GroupPose-R50~\cite{Liu2023GroupPose} & 93.86 & 0.0384 & 0.204 & 63.86 & 0.0481 & 0.721 & 64.45 & 0.0567 & 2.056 \\
\midrule
\textbf{FruitPoseFormer (ours)} & \textbf{94.42} & \textbf{0.0370} & \textbf{0.130} & \textbf{82.35} & 0.0499 & \textbf{0.279} & \textbf{88.22} & \textbf{0.04607} & \textbf{1.125} \\
\bottomrule
\end{tabular}
\end{table*}

\begin{figure*}
\centering
\includegraphics[width=\textwidth]{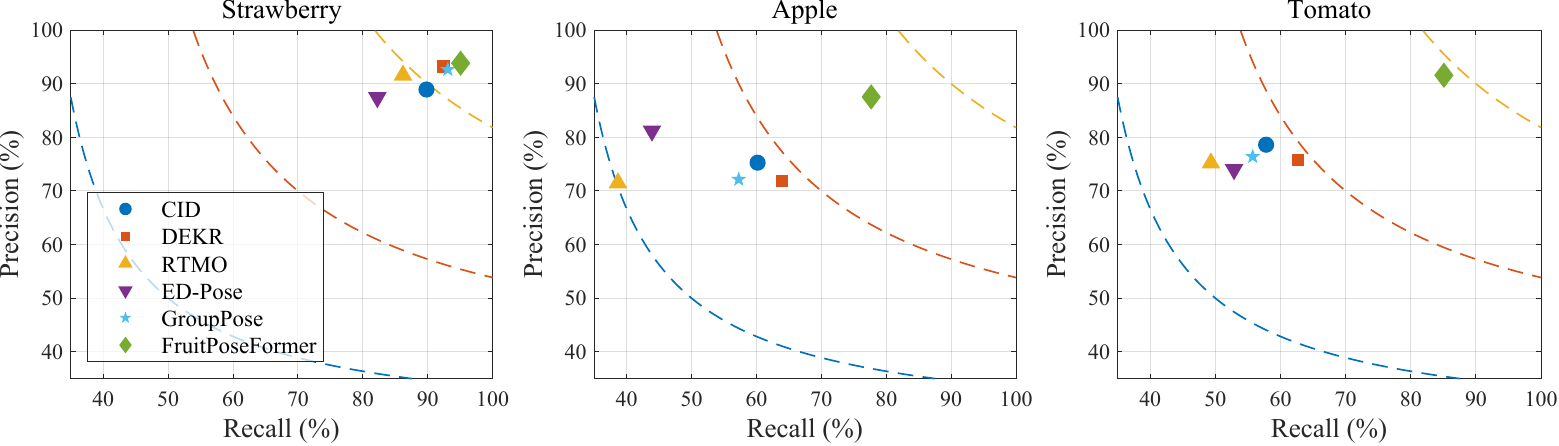}
\caption{Precision--recall operating points on Strawberry, Apple, and
Tomato (left to right). Each marker shows a method at a single fixed test operating point; dashed curves are equal-F1 contours. FruitPoseFormer is indicated by the green diamond.}
\label{fig:sota_pr}
\end{figure*}

The comparison reveals a significant performance gap between Strawberry and the more challenging Apple and Tomato datasets, where occluded canopies and higher fruit density present additional difficulties. On Strawberry, human-pose models perform competitively: GroupPose and DEKR achieve 93.86\% and 93.11\% F1, respectively, and FruitPoseFormer reaches 94.42\%, a modest margin, but with the lowest matched-pose error. The gap is substantially larger on Apple and Tomato, where none of the baselines exceeds 69\% F1. FruitPoseFormer achieves 82.35\% and 88.22\% F1, improving over DEKR, the strongest baseline on both datasets, by 14.66 and 19.61 percentage points. Across all three fruits, the primary advantage is successful recovery of complete semantic poses rather than uniformly smaller localization errors among matched predictions. FruitPoseFormer also reports the lowest C-MAE on all three datasets. Apple further illustrates why localization and recovery must be considered together: ED-Pose and GroupPose obtain lower matched NME than FruitPoseFormer (0.0448 and 0.0481 versus 0.0499), but substantially lower F1, because matched NME is computed only on each model’s successfully recovered poses, it does not measure errors on the same set of fruit instances across methods.

Figure~\ref{fig:sota_pr} places these results in precision--recall space. The relatively close F1 values on Strawberry contrast with the wider separation on Apple and Tomato, where FruitPoseFormer occupies a higher F1 contour than all baselines, reflecting joint precision–recall performance rather than uniform superiority in conditional landmark accuracy.

\subsection{Ablation studies}
\label{sec:ablation}

\begin{figure}
  \centering
  \begin{subfigure}{0.90\linewidth}
  \includegraphics[width=\linewidth]{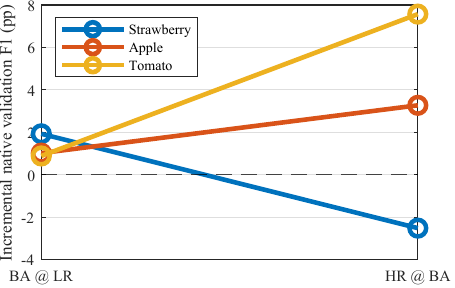}
  \caption{}
  \end{subfigure}
  \begin{subfigure}{0.85\linewidth}
    \includegraphics[width=\linewidth]{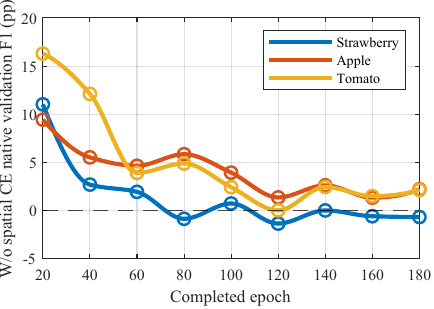}
    \caption{}
  \end{subfigure}
    \caption{Validation ablations across the three fruit datasets. (a) Sequential changes to geometric augmentation and input resolution. (b) Effect of spatial-distribution CE over training.}
    \label{fig:ablation_dynamics}
\end{figure}

\paragraph{Input formulation and resolution.}
We broaden geometric augmentation at $384\times640$ and then increase the input to $576\times960$ under the same broader recipe. Figure~\ref{fig:ablation_dynamics}(a) reports the sequential native
validation-F1 changes at epoch 60. Broader augmentation improves F1 across all three fruits; increasing resolution adds 0.87, 5.33, and 5.72 percentage points on Strawberry, Apple, and Tomato, respectively. Raw gate-valid pose availability does not increase uniformly with this second step, however, decreasing on Tomato despite its F1 improvement. These observations show dataset-dependent benefits from the input recipe, without establishing a resolution-only scaling law or an augmentation--resolution interaction.

\paragraph{Support-conditioned landmark readout.}
We also compare SLR1 with the preceding sparse coordinate head in a matched, 60-epoch on-Apple dataset, repeated with three seeds. SLR1 improves F1 in all seeds by 5.07--6.73 percentage points (mean $5.79\pm0.85$ points), and increases raw true-positive pose counts in each run (see additional results in supplemental Table~\ref{tab:supp_replication}). This provides evidence for the combined readout-and-training change on Apple.

\paragraph{Spatial supervision dynamics.}
We next examine the contribution of spatial cross-entropy (CE), which
supervises the landmark distributions alongside their decoded
coordinates. Figure~\ref{fig:ablation_dynamics}(b) shows an early
validation advantage from spatial CE, with a smaller late-stage gap on
Strawberry than on Apple or Tomato. At the selected test operating points, retaining spatial CE improves Quality F1 by 1.84, 4.82, and 2.61 percentage points on Strawberry, Apple, and Tomato, respectively (Table~\ref{tab:component_ablation}), confirming that distribution supervision benefits the complete prediction-and-selection pipeline beyond its effect on early optimization 

\begin{table*}
\centering
\small
\setlength{\tabcolsep}{4.5pt}
\renewcommand{\arraystretch}{1.12}
\caption{Selected-component ablations on test. Left: effect of spatial-distribution cross-entropy (CE) on Quality F1. Right: scoring variants evaluated with the same frozen Full neural predictions and native-score pose suppression. All F1 values are percentages; $\Delta$s are percentage-point differences (Full minus no spatial CE, and Quality minus Native, respectively).}
\label{tab:component_ablation}
\begin{tabular}{lccc@{\hspace{12pt}}cccc}
\toprule
& \multicolumn{3}{c}{Spatial supervision: Quality F1 (\%)}
& \multicolumn{4}{c}{Readout at fixed full checkpoint: F1 (\%)}\\
\cmidrule(lr){2-4}\cmidrule(lr){5-8}
Dataset & No spatial CE & Full & $\Delta$ & Native & Score-only & Quality & $\Delta_{\rm Q-N}$\\
\midrule
Strawberry & 92.58 & 94.42 & +1.84 & 93.85 & 94.00 & 94.42 & +0.57 \\
Apple & 77.53 & 82.35 & +4.82 & 75.23 & 75.23 & 82.35 & +7.12 \\
Tomato & 85.61 & 88.22 & +2.61 & 79.80 & 80.33 & 88.22 & +8.42 \\
\bottomrule
\end{tabular}
\end{table*}

\paragraph{Geometric quality scoring.}
Table~\ref{tab:component_ablation} isolates the
readout strategy while holding neural predictions and native-score
suppression fixed. Even with native objectness alone, FruitPoseFormer
outperforms the strongest reproduced baseline on Apple and Tomato
(75.23\% vs. 67.69\%, and 79.80\% vs. 68.61\% F1,
respectively). Distribution-informed Quality selection provides further gains of 0.57, 7.12, and 8.42 points on Strawberry, Apple, and Tomato,  indicating that spatial landmark distributions contain pose-quality evidence not fully captured by native objectness. By contrast, Score-only preserves candidate ranking as a monotonic transformation of objectness and changes F1 by at most 0.53 points, confirming that Quality gains reflect geometric discrimination rather than threshold selection.

\subsection{Discussion}
\label{sec:discussion_failure}
\begin{figure}
  \centering
  \begin{subfigure}{0.90\linewidth}
  \includegraphics[width=\linewidth]{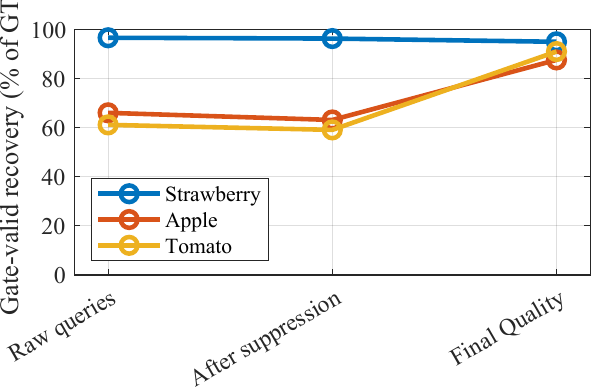}
  \caption{}
  \end{subfigure}
  \begin{subfigure}{0.90\linewidth}
    \includegraphics[width=\linewidth]{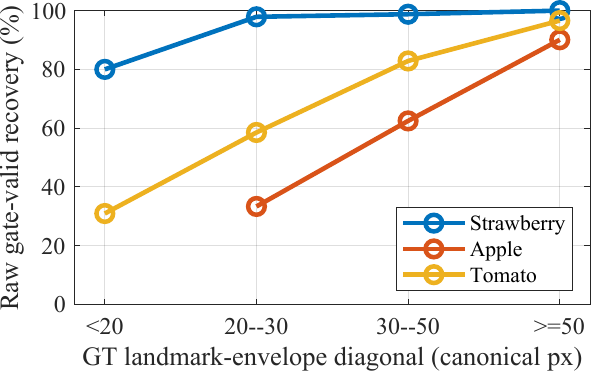}
    \caption{}
  \end{subfigure}
    \caption{Recovery diagnostics on test predictions. (a) Fraction of annotations with at least one gate-valid hypothesis among raw queries, after native-score suppression, and after Quality selection. This existence-based coverage is not one-to-one recall. (b) Raw gate-valid coverage by ground-truth landmark-envelope diagonal in canonical pixels.}
    \label{fig:failure_analysis}
\end{figure}

\paragraph{Scale-dependent recovery.}
A useful distinction emerges between generating a complete fruit pose and selecting it for the final output. Figure~\ref{fig:failure_analysis}(a) tracks the fraction of annotated fruits with at least one gate-valid hypothesis before and after native-score suppression and Quality selection. The latter stages can reject candidates, but cannot recover a pose that was never proposed. Raw coverage exceeds 95\% on Strawberry, whereas Apple and Tomato reveal a stronger dependence on fruit scale (Figure~\ref{fig:failure_analysis}(b)). For landmark-envelope diagonals of at least 50 canonical pixels, the reported raw coverage exceeds 90\% across datasets; below 30 pixels, it falls to approximately 31--33\% in the difficult small-fruit cases. These are coverage measurements, not one-to-one recall. Moreover, the normalized matching gate of 0.10 allows less than three pixels of mean landmark error when the envelope diagonal is below 30 pixels. The decline, therefore, cannot be attributed to backbone resolution alone; instance seeding, support estimation, local landmark evidence, and the scale-normalized evaluation criterion all play significant roles. Improving small-instance pose generation is a more direct route to higher recall than rescoring an incomplete candidate set.

\paragraph{Computational efficiency.}
Table~\ref{tab:computational_efficiency} compares neural-forward costs at $384\times640$ resolution under FP16 (batch size 1) on an RTX A6000. FruitPoseFormer uses 35.85M parameters and 85.99 profiled GFLOPs, achieving 29.79,ms median latency and 221.3,MiB peak allocated GPU memory—ranking second-lowest in FLOPs and latency and lowest in peak memory among the compared methods. RTMO-M remains smaller and faster (21.91M parameters; 14.09,ms), illustrating the trade-off between pose-recovery accuracy and inference cost. Note that profiled FLOPs are approximate (omitting custom operators), and because these timings exclude pose suppression, PQR1, and other post-processing at a lower resolution than the $576\times960$ accuracy operating point, they do not reflect end-to-end runtime at that setting. 

\begin{table}
\centering
\small
\setlength{\tabcolsep}{2pt}
\renewcommand{\arraystretch}{1.12}
\caption{ Neural-forward cost at $384\times640$ with batch size one and FP16 on an NVIDIA RTX A6000. Latency is the median over 1,000 iterations after 100 warmup iterations; VRAM is peak allocated GPU memory.}
\label{tab:computational_efficiency}

\begin{tabular}{@{}lcccc@{}}
\toprule
Method
& \shortstack{Params\\(M)$\downarrow$}
& GFLOPs$\downarrow$
& \shortstack{Latency\\(ms)$\downarrow$}
& \shortstack{VRAM\\(MiB)$\downarrow$} \\
\midrule

CID-HRNet-W32~\cite{Wang2022CID}
& 29.36
& 159.99
& 37.16
& 386.8 \\

DEKR-HRNet-W32~\cite{Geng2021DEKR}
& 29.40
& 159.44
& 37.54
& 327.2 \\

RTMO-M~\cite{Lu2024RTMO}
& \textbf{21.91}
& \textbf{75.23}
& \textbf{14.09}
& 274.0 \\

ED-Pose-R50~\cite{Yang2023EDPose}
& 47.95
& 191.47
& 55.90
& 394.9 \\

GroupPose-R50~\cite{Liu2023GroupPose}
& 49.30
& 190.11
& 35.20
& 403.2 \\

\midrule

\textbf{FruitPoseFormer (ours)}$^{\dagger}$
& 35.85
& 85.99
& 29.79
& \textbf{221.3} \\

\bottomrule
\end{tabular}

\begin{minipage}{0.98\columnwidth}
\footnotesize
$^{\dagger}$ FruitPoseFormer is evaluated at $384\times640$ here only for
the common-resolution computational-cost comparison; its reported pose
accuracy elsewhere in the paper remains measured at the retained
$576\times960$ operating point.
\end{minipage}
\end{table}

\begin{figure}
\centering
\includegraphics[width=\linewidth]{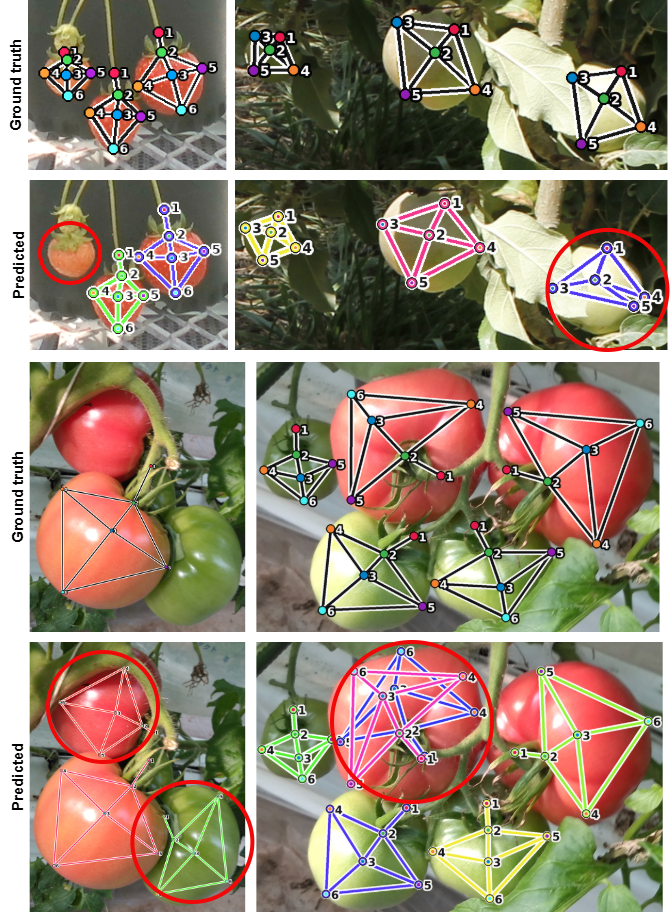}
\caption{Representative failure cases; red circles mark the relevant
regions. Top-left: a missed Strawberry instance. Top-right: an Apple
pose with displaced landmarks. Bottom: Tomato predictions on visible
regions without corresponding annotations and multiple retained
hypotheses for one fruit. Dark skeletons show ground truth;
instance-specific colors show predictions. Numbers identify semantic
landmarks.}
\label{fig:limitations_examples}
\end{figure}

\paragraph{Limitations.}
Figure~\ref{fig:limitations_examples} shows three distinct failure modes. A fruit can be missed when the instance-seeding and refinement stages fail to produce a gate-valid complete pose; because PQR1 only re-scores existing hypotheses, it cannot recover an instance that is absent from the raw query set. Landmark or whole-pose mislocalization can occur when weak or ambiguous local evidence shifts the SLR1 spatial distribution within an imprecise predicted support, causing its expectation to move away from the correct semantic location. Tomato further exposes two distinct cases: visually plausible predictions may occur on unannotated fruit regions and are counted as false positives, while multiple hypotheses for one fruit can survive suppression when their predicted landmark geometries differ beyond the fixed duplicate threshold. These examples are consistent with the quantitative recovery analysis, which identifies raw complete-pose availability as a major bottleneck for Apple and Tomato. The present models are trained separately for each fruit and predict 2D semantic landmarks; cross-fruit transfer, metric 3D pose, and downstream harvesting performance remain for future work.

\section{Conclusion}
\label{sec:conclusion}

We presented FruitPoseFormer, a detector-free framework that jointly discovers fruit instances and predicts their ordered semantic landmarks from full images. Geometry-aware instance queries predict fruit supports that guide a support-conditioned spatial landmark readout, connecting scene-level instance reasoning with local landmark evidence. The resulting spatial distributions provide continuous coordinates through expectation decoding and inform a separate pose-quality readout that improves complete-pose selection without modifying predicted coordinates. Experiments on Strawberry, Apple, and Tomato demonstrate substantially higher pose-recovery F1 than five reproduced multi-instance baselines, with the largest gains on the denser, more challenging Apple and Tomato datasets. The analysis identifies complete-pose recovery as the primary bottleneck, particularly for small fruits where raw candidate availability falls sharply. Distribution-informed scoring improves pose selection among existing candidates but cannot recover hypotheses absent from the raw set, making small-instance pose generation the most direct path to higher recall. Cross-fruit transfer, metric 3D pose recovery, and downstream robotic harvesting performance remain important directions for future work.

\section*{Code and Data Availability}
The source code, supporting materials and data is available at \url{https://github.com/TAMU-ARIA-Lab/FruitPoseFormer}.

\section*{Acknowledgments}
This research is partially supported by the United States Department of Agriculture (USDA)'s National Institute of Food and Agriculture (NIFA) Research Capacity Fund Hatch Program: TEX09954 (Accession No. 7002248) and Research Capacity Fund Multistate Hatch Program: TEX0-1-9916 (Accession No. 7008389). This publication is also supported by the Texas A\&M University Division of Research Targeted Proposal Teams (TPT) funding program and Texas A\&M AgriLife Research. Any opinions, findings, conclusions, or recommendations expressed in this publication are those of the authors and should not be construed to represent any official USDA or U.S. Government determination or policy. 

\printcredits

\section*{Declaration of generative AI and AI-assisted technologies}
The authors used ChatGPT (OpenAI) to assist with drafting and revising manuscript text, including improvements to language, clarity and organisation. The authors checked and edited the suggested content and accept responsibility for the accuracy and integrity of the final manuscript.

\bibliographystyle{cas-model2-names}

\bibliography{source}

\clearpage
\makeatletter
\immediate\write\@auxout{%
  \string\gdef\string\MainPageTotal{%
    \number\numexpr\value{page}-1\relax}}
\makeatother

\twocolumn[{%
\begin{minipage}{\textwidth}
\raggedright

{\LARGE
FruitPoseFormer: Multi-Instance Fruit Pose Estimation with Support-Conditioned Spatial Readout\par}

\vspace{8pt}

{\Large\bfseries Supplementary Material\par}

\vspace{15pt}
\end{minipage}%
}]


\setcounter{page}{1}
\renewcommand{\thepage}{S\arabic{page}}
\renewcommand{\lastpage}{S\SuppPageTotal}


\setcounter{section}{0}
\setcounter{subsection}{0}
\setcounter{subsubsection}{0}

\renewcommand{\thesection}{S\arabic{section}}
\renewcommand{\thesubsection}{\thesection.\arabic{subsection}}
\renewcommand{\thesubsubsection}{\thesubsection.\arabic{subsubsection}}


\setcounter{figure}{0}
\renewcommand{\thefigure}{S\arabic{figure}}


\setcounter{table}{0}
\renewcommand{\thetable}{S\arabic{table}}


\setcounter{equation}{0}
\renewcommand{\theequation}{S\arabic{equation}}

\renewcommand{\theHsection}{supp.\arabic{section}}
\renewcommand{\theHfigure}{supp.\arabic{figure}}
\renewcommand{\theHtable}{supp.\arabic{table}}
\renewcommand{\theHequation}{supp.\arabic{equation}}


This supplement provides extended input-recipe
comparisons, the readout replication, and additional analyses of
pose selection, recovery, and inference cost. It also specifies the qualitative
and intermediate visualizations that complement the main-paper figures.
The architecture, training objective, dataset summary, and benchmark
comparison are given in the main paper and are not repeated here.

\section{Extended input-recipe comparisons}
\label{sec:supp_input}

The input recipe influences both fruit-instance discovery and the local
spatial evidence used for landmark estimation. We examine this relation
on the Strawberry, Apple, and Tomato validation sets, containing 331, 227, and 984 annotated fruits, respectively. In addition to native-score pose F1, we report $T_{\rm raw}$, the maximum number of annotations that can be matched one-to-one to raw queries under the fixed normalized pose-error gate of $0.10$. This GT-assisted measure describes the availability of complete poses before duplicate suppression and confidence selection, rather than the recall of the returned set.

\paragraph{Ordered epoch-60 comparison.}
We first broaden geometric augmentation at $384\times640$, then increase resolution to $576\times960$ while retaining that augmentation. The Standard recipe uses rotations within $\pm10^\circ$ and scaling in $[0.9,1.1]$; Broad uses $\pm30^\circ$ and $[0.75,1.25]$. Table~\ref{tab:supp_resolution} reports the resulting measurements at
epoch 60. Broader augmentation raises native F1 by 1.59, 10.08, and 8.34 percentage points on Strawberry, Apple, and Tomato, respectively, with more raw gate-valid matches in every case. The subsequent resolution increase adds 0.87, 5.33, and 5.72 F1 points, respectively. The associated changes in $T_{\rm raw}$ are not uniform: Strawberry and Apple gain 11 and 14 raw matches, whereas Tomato loses 40 despite its higher native F1. Thus, a better final operating point need not coincide with a larger pool of raw gate-valid poses. Because the Standard+HR arm is absent, the ordered comparison does not establish an augmentation--resolution interaction.

\begin{table}
\centering
\small
\setlength{\tabcolsep}{2.45pt}
\renewcommand{\arraystretch}{1.12}
\caption{Epoch-60 input-recipe comparison on the corrected validation
sets. Standard LR and Broad LR use $384\times640$; Broad+HR uses
$576\times960$. F1 is the native-score pose F1 (\%); $T_{\rm raw}$
is the maximum one-to-one raw-query matching count under the fixed pose gate.}
\label{tab:supp_resolution}
\begin{tabular}{@{}lrr@{\hspace{5pt}}rr@{\hspace{5pt}}rr@{}}
\toprule
& \multicolumn{2}{c}{Standard LR} & \multicolumn{2}{c}{Broad LR}
& \multicolumn{2}{c}{Broad+HR} \\
\cmidrule(lr){2-3}\cmidrule(lr){4-5}\cmidrule(l){6-7}
Dataset & F1 & $T_{\rm raw}$ & F1 & $T_{\rm raw}$ & F1 & $T_{\rm raw}$ \\
\midrule
Strawberry & 87.99 & 263 & 89.59 & 271 & 90.46 & 282 \\
Apple      & 62.13 & 119 & 72.21 & 176 & 77.54 & 190 \\
Tomato     & 58.37 & 730 & 66.71 & 952 & 72.43 & 912 \\
\bottomrule
\end{tabular}
\end{table}

\begin{figure*}
\centering
\begin{subfigure}[t]{0.48\textwidth}
  \centering
  \includegraphics[width=\linewidth]{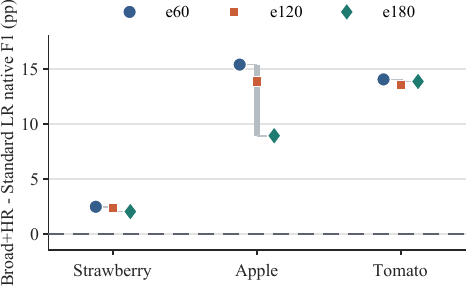}
  \caption{Native pose F1.}
\end{subfigure}\hfill
\begin{subfigure}[t]{0.48\textwidth}
  \centering
  \includegraphics[width=\linewidth]{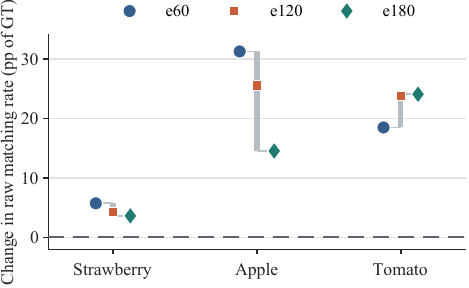}
  \caption{Raw gate-valid pose recovery.}
\end{subfigure}
\caption{Broad+HR minus Standard-LR differences at epochs 60, 120, and 180: (a) native F1 in percentage points and (b) maximum raw one-to-one matching rate, $100\Delta T_{\rm raw}/N_{\rm GT}$. Connectors span observed epoch values, not confidence intervals.}
\label{fig:supp_fullbudget}
\end{figure*}

\paragraph{Matched-epoch recipe contrast.}
Table~\ref{tab:supp_fullbudget} compares Standard LR with Broad+HR
at epochs 120 and 180, using each checkpoint's native-score operating point. These are matched-epoch snapshots, not the best checkpoints selected from the complete search $\mathcal E=\{20,40,\ldots,180\}$. Broad+HR gives higher recorded F1 and raw matching cardinality at both epochs for every fruit. At epoch 180, raw recovery increases by 12, 33, and 237 matches, or $3.63$, $14.54$, and $24.09$ percentage points of the respective validation annotation totals. Figure~\ref{fig:supp_fullbudget} shows the corresponding F1 and raw-recovery differences at all three reported epochs. As the two recipes differ in both augmentation and resolution, their contrast does not isolate either factor or change the frozen test model-selection protocol.

\begin{table}
\centering
\small
\renewcommand{\arraystretch}{1.12}
\caption{Matched-epoch native validation F1 (\%) and raw matching counts
for the Standard-LR and Broad+HR recipes. Both use the same corrected
fruit-specific validation population. These snapshots do not represent
a best-checkpoint comparison over the full epoch search.}
\label{tab:supp_fullbudget}
\begin{tabular}{lccc@{\hspace{15pt}}cc}
\toprule
& & \multicolumn{2}{c}{Standard LR} & \multicolumn{2}{c}{Broad+HR} \\
\cmidrule(lr){3-4}\cmidrule(lr){5-6}
Dataset & Epoch & F1 (\%) & $T_{\rm raw}$ & F1 (\%) & $T_{\rm raw}$ \\
\midrule
\multirow{2}{*}{Strawberry}
  & 120 & 88.36 & 263 & 90.64 & 277 \\
  & 180 & 90.34 & 275 & 90.40 & 287 \\
\addlinespace[2pt]
\multirow{2}{*}{Apple}
  & 120 & 65.71 & 117 & 79.58 & 175 \\
  & 180 & 71.71 & 147 & 80.64 & 180 \\
\addlinespace[2pt]
\multirow{2}{*}{Tomato}
  & 120 & 61.43 & 641 & 74.98 & 875 \\
  & 180 & 65.54 & 735 & 79.41 & 972 \\
\bottomrule
\end{tabular}
\end{table}

\section{Component controls and repeated-seed evidence}
\label{sec:supp_components}

\paragraph{Support-conditioned readout replication.}
The transition from the preceding sparse coordinate head to SLR1 was examined on an earlier Apple internal-development partition, with 497 fitting images (1,059 fruits) and 124 disjoint images (280 fruits). Three paired seeds (2026--2028) share initialization of common tensors and a 60-epoch budget; SLR1-specific tensors are initialized separately. Across all pairs, SLR1 improves F1 by $5.07$--$6.73$ points (Table~\ref{tab:supp_replication}), averaging $5.79\pm0.85$ points (sample standard deviation). Raw TP also rises by 8--18.  As SLR1 replaces both the coordinate readout and its associated training objective, this experiment supports their combined effect on the internal Apple partition; it does not isolate either component or measure training-seed variation on the final benchmark. 

\begin{table}
\centering
\footnotesize
\renewcommand{\arraystretch}{1.12}
\caption{Matched Apple internal-development comparison of the preceding sparse coordinate head and SLR1. Both variants are trained for 60 epochs per seed. The separate development partition contains 497 fitting images/1,059 fruits and 124 disjoint images/280 fruits. Raw TP denotes the recorded pre-selection diagnostic (preceding head/SLR1); results are not measurements on the validation or test sets.}
\label{tab:supp_replication}

\begin{tabular}{@{}crrrr@{}}
\toprule
Seed
& \shortstack{Preceding head\\F1 (\%)}
& \shortstack{SLR1\\F1 (\%)}
& \shortstack{$\Delta$ F1\\(pp)}
& \shortstack{Raw TP\\preceding/SLR1} \\
\midrule
2026 & 68.49 & 74.06 & +5.57 & 221/235 \\
2027 & 68.17 & 73.24 & +5.07 & 219/227 \\
2028 & 68.54 & 75.27 & +6.73 & 217/235 \\
\bottomrule
\end{tabular}
\end{table}

\paragraph{Spatial-supervision control.}
The loss-only control retains SLR1's forward architecture and all other objectives, setting the spatial cross-entropy coefficient from $0.25$ to zero. Each trained variant independently selects a neural checkpoint by native-score of validation F1, then receives its own train-fitted Quality readout and selected cutoff. On corrected test, retaining spatial supervision improves Quality F1 by $1.84$, $4.82$, and $2.61$
points on Strawberry, Apple, and Tomato, respectively. Because the loss can change decoded coordinates as well as the distributions used for selection, this is an effect on the full prediction-and-selection pipeline, not a fixed-coordinate localization comparison.

\section{Additional pose-selection analysis}
\label{sec:supp_readout_analysis}

The main paper compares Native, Score-only, and Quality selection on fixed FruitPoseFormer predictions. Here we examine their operating points more closely. All three readouts use the same landmark coordinates and native-score suppression survivors; only the scoring rule and its validation-selected cutoff differ. Relative to Native, Score-only changes F1 by $+0.15$, $0.00$, and $+0.53$ percentage points on Strawberry, Apple, and Tomato, respectively, on the test. Quality yields larger gains of $+0.57$, $+7.12$, and $+6.33$ points. The difference is modest on Strawberry but substantial on Apple and Tomato, where objectness alone is less informative for selecting complete poses. Table~\ref{tab:supp_readouts} reports the corresponding scoring statistics.    

\begin{table}
\centering
\small
\setlength{\tabcolsep}{5pt}
\renewcommand{\arraystretch}{1.12}
\caption{Fixed-prediction test scoring comparison. Landmark coordinates and native-score duplicate-suppression survivors are unchanged within each fruit; the readout and its validation-selected cutoff determine the returned set.}
\label{tab:supp_readouts}
\begin{tabular}{llccc}
\toprule
Dataset & Readout & F1 (\%) & P (\%) & R (\%)\\
\midrule
Strawberry & Native & 93.85 & 90.28 & 92.07 \\
 & Score-only & 92.30 & 91.54 & 93.07 \\
 & Quality & 94.42 & 93.80 & 95.06 \\
\midrule
Apple & Native & 75.23 & 74.45 & 74.12 \\
 & Score-only & 74.72 & 75.04 & 74.40 \\
 & Quality & 82.35 & 87.50 & 77.78 \\
\midrule
Tomato & Native & 79.80 & 82.59 & 81.21 \\
 & Score-only & 83.89 & 84.15 & 83.64 \\
 & Quality & 88.22 & 91.59 & 85.09 \\
\bottomrule
\end{tabular}
\end{table}

\paragraph{Ranking versus pose-quality information.}
Score-only applies a strictly increasing transformation $g$ to native
objectness. Such a transformation preserves candidate ranking and,
when all thresholds are available, the set of possible selections:
\begin{equation}
\{i:g(s_i)\geq t\}=\{i:s_i\geq g^{-1}(t)\}.
\label{eq:supp_monotone_selection}
\end{equation}
Its small operating-point differences can arise from a finite cutoff grid and validation-based threshold selection, rather than additional pose information. Quality instead incorporates landmark-distribution statistics and can change the ordering of the surviving candidates. The larger Apple and Tomato gains therefore reflect a different selection signal, not new landmark hypotheses or coordinate refinement.

\paragraph{Interpretation of the quality score.}
PQR1 is fitted on train predictions with the neural estimator frozen. A positive fitting label means that a prediction has at least one annotation within the pose-error gate, not that it receives a unique true-positive assignment after matching. Furthermore, the fitting images also trained the neural estimator, so the resulting score is not established as a calibrated probability of pose correctness. PQR1 can improve the precision--recall operating point by selecting among existing candidates, but cannot restore poses missing from the raw query set or removed by native-score suppression.

\section{Recovery and scale diagnostics}
\label{sec:supp_diagnostics}

\paragraph{Coverage versus one-to-one recovery.}
The main-paper analysis asks whether an annotated fruit has at least one
pose hypothesis within the matching gate. This existence-based measure
is different from recovering distinct fruits through one-to-one matching.
Let $S_{n,r}$ be the candidates in image $n$ at stage
$r\in\{\mathrm{raw},\mathrm{nms},\mathrm{sel}\}$, and let $\mathcal A_n$
be its annotations. Using the benchmark pose error $e_{ij}$ and gate
of $0.10$, the coverage count is
\begin{equation}
C_r=\sum_n\sum_{j\in\mathcal A_n}
\mathbf 1\!\left[\exists i\in S_{n,r}:e_{ij}\leq0.10\right].
\label{eq:supp_coverage}
\end{equation}
A prediction can satisfy the gate for more than one annotation, so
coverage need not equal the number of uniquely matched fruits. Let
$T_r$ be the sum of the maximum gated one-to-one matching cardinalities.
Since suppression and selection remove candidates without adding new
ones, $T_{\rm sel}\leq T_{\rm nms}\leq T_{\rm raw}\leq C_{\rm raw}$.
For $G$ annotations, the unmatched cardinality can be written as
\begin{equation}
\begin{aligned}
G-T_{\rm sel}={}&(G-T_{\rm raw})
 +(T_{\rm raw}-T_{\rm nms})\\
&+(T_{\rm nms}-T_{\rm sel}).
\end{aligned}
\label{eq:supp_recovery_decomposition}
\end{equation}
These terms quantify the raw-candidate deficit and the additional
gaps after duplicate suppression and final selection. Each stage is
matched independently; the differences do not identify the same
missing fruits throughout the pipeline.

\begin{table*}
\centering
\small
\renewcommand{\arraystretch}{1.12}
\caption{Recovery under maximum one-to-one matching at successive
inference stages on test dataset. $G$ is the annotation count; $T_{\rm raw}$,
$T_{\rm nms}$, and $T_{\rm sel}$ are the gated matching cardinalities
before suppression, after native-score suppression, and after Quality
selection. The gaps are differences between these counts. Their sum
agrees numerically with the benchmark FN; exact evaluator equivalence
requires image-level matching verification.}
\label{tab:supp_recovery}
\begin{tabular}{lcccccccc}
\toprule
Dataset & $G$ & $T_{\rm raw}$ & $T_{\rm nms}$ & $T_{\rm sel}$
& Raw gap & Suppression gap & Selection gap & FN\\
\midrule
Strawberry & 668 & 641 & 638 & 635 & 27 & 3 & 3 & 33\\
Apple      & 450 & 373 & 364 & 350 & 77 & 9 & 14 & 100\\
Tomato     & 1945 & 1723 & 1711 & 1655 & 222 & 12 & 56 & 290\\
\bottomrule
\end{tabular}
\end{table*}

\begin{figure}
\centering
\includegraphics[width=\linewidth]{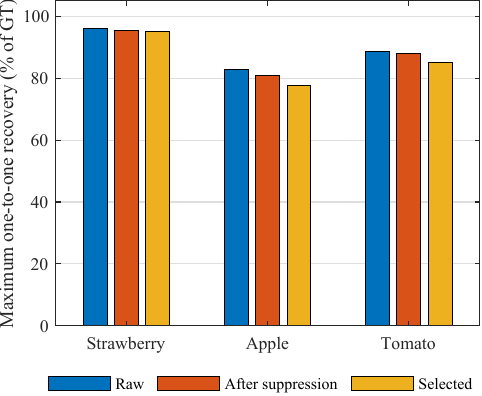}
\caption{One-to-one pose availability across inference stages on test.
Bars show $100T_r/G$ before native-score suppression, after suppression,
and after Quality selection. Maximum gated matching is evaluated
separately on each stage's candidate set.}
\label{fig:supp_stage_availability}
\end{figure}

\begin{figure}
\centering
\includegraphics[width=\linewidth]{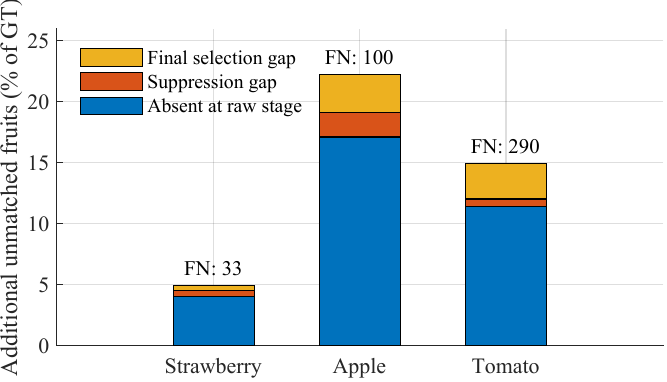}
\caption{Decomposition of unmatched TEST annotations. The stacked
fractions are $(G-T_{\rm raw})/G$ (raw deficit),
$(T_{\rm raw}-T_{\rm nms})/G$ (suppression gap), and
$(T_{\rm nms}-T_{\rm sel})/G$ (selection gap). These are aggregate
matching-cardinality differences, not tracked fruit identities.}
\label{fig:supp_stage_gaps}
\end{figure}

\paragraph{Where recovery is lost.}
Table~\ref{tab:supp_recovery} reports the stage counts, while Figures~\ref{fig:supp_stage_availability} and~\ref{fig:supp_stage_gaps} show the corresponding recovery rates and unmatched fractions. Most of the final deficit is already present in the raw set: the raw shortfall accounts for 27 of 33 unmatched-count units on Strawberry, 77 of 100 on Apple, and 222 of 290 on Tomato. Native-score suppression adds relatively small losses; final selection contributes further matching-cardinality gaps of 3, 14, and 56, respectively. Thus, pose-quality selection changes the returned set but cannot overcome missing raw candidates. These aggregate gaps do not by themselves identify which instance-encoding or landmark-localization operation
caused a raw miss.

\paragraph{Relation to fruit scale.}
The main paper additionally examines raw gate-valid coverage by
landmark-envelope scale (Figure~\ref{fig:failure_analysis}). Scale
composition and conditional recovery answer different questions: for
bin $b$, $G_b/G$ is the proportion of annotations at that scale,
whereas $C_{{\rm raw},b}/G_b$ is the fraction having a gate-valid raw
hypothesis. The bins use canonical landmark-envelope diagonals of
$[0,20)$, $[20,30)$, $[30,50)$, and $[50,\infty)$ pixels; empty
bins have undefined coverage. The aggregate stage counts above cannot
recover these per-bin quantities or establish that small-fruit errors
arise from feature resolution or occlusion. In particular, the fixed
normalized pose gate allows less absolute landmark error for smaller
fruit envelopes. Scale annotations serve only the diagnostic analysis,
not inference-time support estimation or threshold selection.

\section{Runtime at the accuracy input resolution}
\label{sec:supp_runtime}
The main paper profiles neural-forward cost at a common $384\times640$ input. Table~\ref{tab:supp_runtime} instead records batch-one network and decoded-image pipeline timing at $576\times960$. Neural-forward latency is similar across the three fruit models, with medians of 34.55--36.03\,ms. However, the decoded-image pipeline requires approximately 61\,ms for Strawberry and Apple, compared with 100.49\,ms for Tomato. This difference highlights the additional cost of the inference pipeline, although the available measurements do not isolate which processing stages account for the higher Tomato latency.

\begin{table}
\centering
\small
\setlength{\tabcolsep}{4pt}
\renewcommand{\arraystretch}{1.12}
\caption{FruitPoseFormer inference cost at $576\times960$ on an NVIDIA
RTX A6000 using batch-one mixed-precision inference. Network timing
measures neural-forward execution, while pipeline timing includes
preprocessing and post-processing from decoded RGB input. Parameters
exclude the ten-coefficient logistic readout.}
\label{tab:supp_runtime}

\begin{tabular}{@{}lccccc@{}}
\toprule
& & \multicolumn{2}{c}{Network (ms)}
  & \multicolumn{2}{c}{Pipeline (ms)} \\
\cmidrule(lr){3-4}\cmidrule(lr){5-6}
Dataset
& \shortstack{Parameters\\(M)}
& Median & P95 & Median & P95 \\
\midrule
Strawberry & 35.8459 & 36.03 & 40.46 & 61.37 & 64.17 \\
Apple      & 35.8456 & 34.55 & 36.44 & 60.84 & 62.86 \\
Tomato     & 35.8511 & 34.60 & 35.87 & 100.49 & 105.21 \\
\bottomrule
\end{tabular}
\end{table}

The measurements use the first 100 train set images by identifier, with
20 warmup and 128 timed iterations. Network latency is measured using
CUDA events on GPU-resident inputs. Pipeline timing begins with
decoded RGB and includes preprocessing, host-to-device transfer,
neural inference, native-score pose suppression, PQR1 scoring, and
coordinate mapping. Disk access, image decoding, model loading, and
serialization are excluded. Timing uses batch size one, whereas
accuracy evaluation uses batch size four.

These results characterize the recorded workstation configurations
and workload, rather than end-to-end latency across the full test
sets. The difference between network and pipeline medians should
also not be interpreted as a measured post-processing median, which
would require paired stage-level timings. Because the recorded Apple
and Tomato readouts differ from later benchmark versions, their
pipeline measurements serve as deployment-cost references rather
than exact timing estimates for the final configurations.

\section{Intermediate model outputs}
\label{sec:intermediate}

\begin{figure*}
\centering
\includegraphics[width=\textwidth]{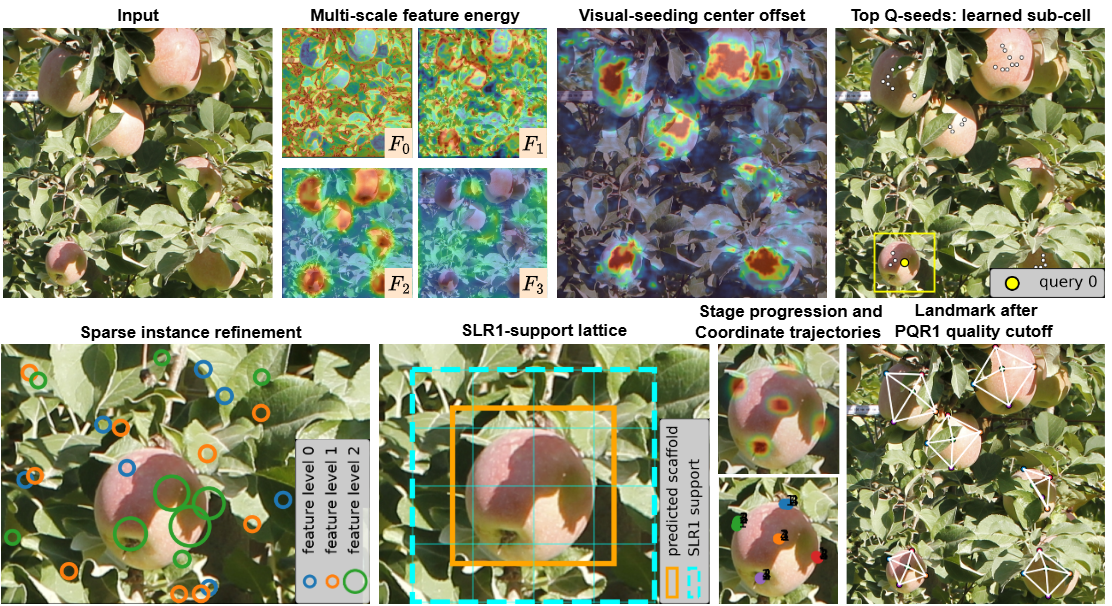}
\caption{Intermediate FruitPoseFormer outputs on an Apple scene.
Top: RGB input; multiscale feature-energy maps ($F_0$--$F_3$);
visual-seeding response; and image-derived instance seeds, with a
query highlighted. Bottom: sparse instance-refinement samples from
three feature levels; predicted support (orange) and expanded SLR1
sampling region (dashed cyan, with a schematic lattice); an example
landmark-response map and successive coordinate estimates; and final
poses retained after native-score suppression and PQR1 selection.
Feature-energy and response overlays are visual diagnostics, not
calibrated uncertainty estimates.}
\label{fig:supp_intermediate}
\end{figure*}

Figure~\ref{fig:supp_intermediate} illustrates how full-image evidence
progresses from instance discovery to selected fruit poses. Multiscale
feature responses and the visual-seeding field provide image-derived
query centers, which are refined through sparse sampling from three
feature levels. A predicted fruit support then defines the enlarged
region where SLR1 gathers landmark evidence; the response and
coordinate overlays illustrate the subsequent landmark refinement.
The final panel shows the poses retained after native-score suppression
and PQR1 selection. These views explain the inference path: feature-energy maps are not
attention maps, and the quality readout does not alter coordinates.

\section{Additional qualitative results}
\label{sec:supp_qualitative}

\begin{figure*}
\centering
\includegraphics[width=.65\textwidth]{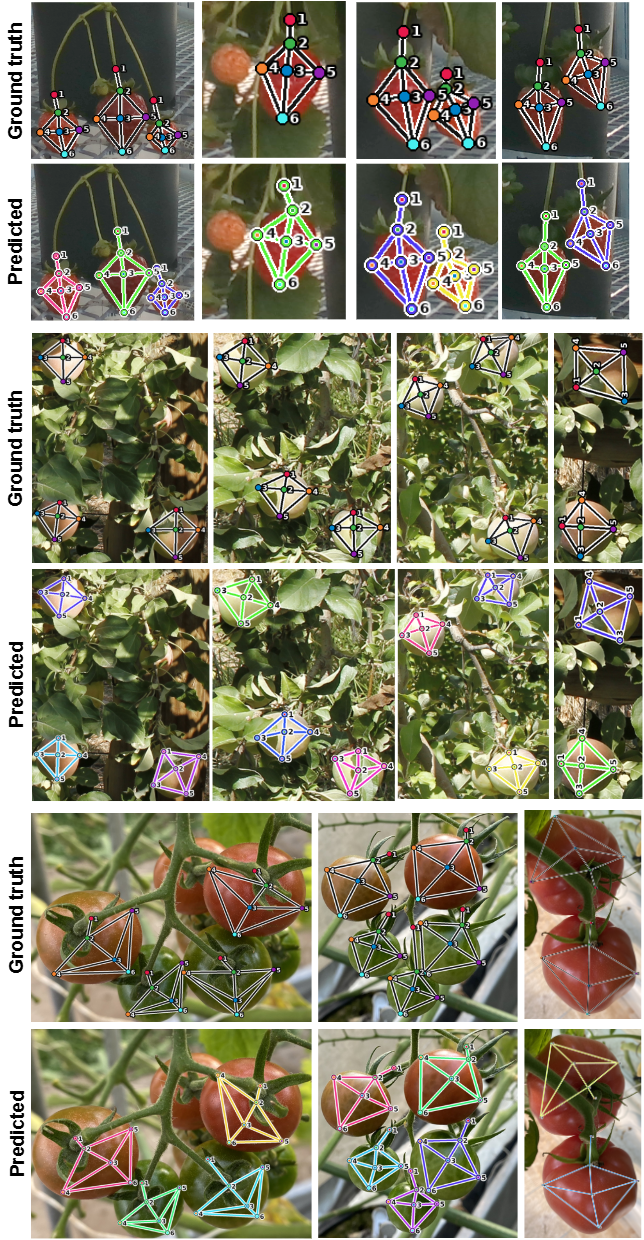}
\caption{Additional semantic fruit-pose examples. From top to bottom,
Strawberry (six landmarks), Apple (five), and Tomato (six) are shown in
paired rows, with ground-truth configurations above and FruitPoseFormer
predictions below for corresponding scenes. Distinct colors separate
predicted instances, while numbers indicate the dataset-specific
landmark identities. Matching outcomes are determined by the fixed
pose-evaluation protocol, not by visual inspection.}
\label{fig:supp_qualitative}
\end{figure*}

Figure~\ref{fig:supp_qualitative} extends the main-paper examples with
additional Strawberry, Apple, and Tomato scenes evaluated through
full-image inference. For each fruit, ground-truth landmark configurations
are paired with the predicted poses on the same images, illustrating
instance association and landmark placement under different fruit
arrangements and foliage. These examples complement the quantitative
evaluation; visual agreement alone does not determine a gate-valid match.

\clearpage
\makeatletter
\immediate\write\@auxout{%
  \string\gdef\string\SuppPageTotal{%
    \number\numexpr\value{page}-1\relax}}
\makeatother
\end{document}